\documentclass[10pt,twocolumn,letterpaper]{article}

\usepackage[pagenumbers]{cvpr} 
\usepackage{comment}

\usepackage{algorithm}
\usepackage{algpseudocode}

\usepackage{booktabs}
\usepackage{multirow}
\usepackage[table]{xcolor}
\usepackage{tabularx}
\usepackage{array}

\definecolor{cvprblue}{rgb}{0.21,0.49,0.74}
\usepackage[pagebackref,breaklinks,colorlinks,allcolors=cvprblue]{hyperref}

\usepackage{graphicx}

\def\confName{CVPR}
\def\confYear{2027}

\title{PanoViT: Applying Spherical Geometry to Vision
Transformers \\ for Efficient 360° Panoramic Understanding}

\author{Eunji Chon \quad
Inpyo Song \quad
Jangwon Lee \\
SungkyunKwan University \\
{\tt\small \{eunjiamy, songinpyo, leejang\}@skku.edu}
}

\begin{document}

\maketitle

\begin{abstract}
    Despite the strong generalizability of vision foundation models, they struggle to achieve comparable performance on panoramic images due to spatial distortion and horizontal boundary discontinuity. Existing methods attempt to mitigate distortion by replacing conventional square patches with tangent patches. However, they retain the original patch locations and strides, resulting in severe oversampling near the poles. This leads to computational redundancy and conflicts with the non-overlapping patch sampling used in Vision Transformers. To address these limitations, we propose PanoViT, which adjusts tangent patch sampling to reduce overlap from 81.5\% to 1.3\%. We further introduce a 3D RoPE that incorporates continuous spherical geometry into positional encoding while adapting to varying input resolutions. Experiments on panoramic depth estimation and semantic segmentation demonstrate that PanoViT outperforms directly finetuned vision foundation models and achieves competitive performance with state-of-the-art methods. Furthermore, PanoViT reduces the number of patches by 36.1\%, significantly improving efficiency. PanoViT can be applied to various ViT architectures, addressing spatial distortion and boundary discontinuity while improving computational efficiency.
\end{abstract}

\section{Introduction}
\label{sec:introduction}
360-degree cameras capture the full surroundings of the camera, making them useful in various domains, including virtual reality~\cite{feng2022360}, autonomous driving~\cite{schon2021mgnet}, and assistive applications. To enhance their utility, various panoramic scene understanding tasks have been extensively studied~\cite{song2025view360, fernandez2020corners, yun2021panoavqa}, such as panoramic depth estimation~\cite{cao2025panda, jiang2025da360, li2022omnifusion} and semantic segmentation~\cite{chamseddine2026panosamic, zheng2024openseg, zhang2022deformable}.
However, panoramic images have unique characteristics compared to images captured with a normal field of view (NFoV), and therefore require special care. For instance, vision foundation models,
which have become the de facto standard for a wide range of vision tasks~\cite{carion2026sam3, lin2025da3, oquab2023dinov2}, are generally trained on NFoV images and thus often exhibit degraded performance on panoramic images, whose representations can introduce pose substantial challenges~\cite{guo2025anycam, zhong2025omnisam}.
To be specific, a common representation for panoramic imagery is the equirectangular projection (ERP), which maps a spherical scene onto a flat image, capturing a full 360-degree view.
This projection introduces major challenges for foundation models:
\textbf{spatial distortion}, \textbf{horizontal boundary discontinuity}, and high resolution that leads to \textbf{high inference cost}.
\begin{figure}[t]
    \centering
    \includegraphics[width=1\linewidth]{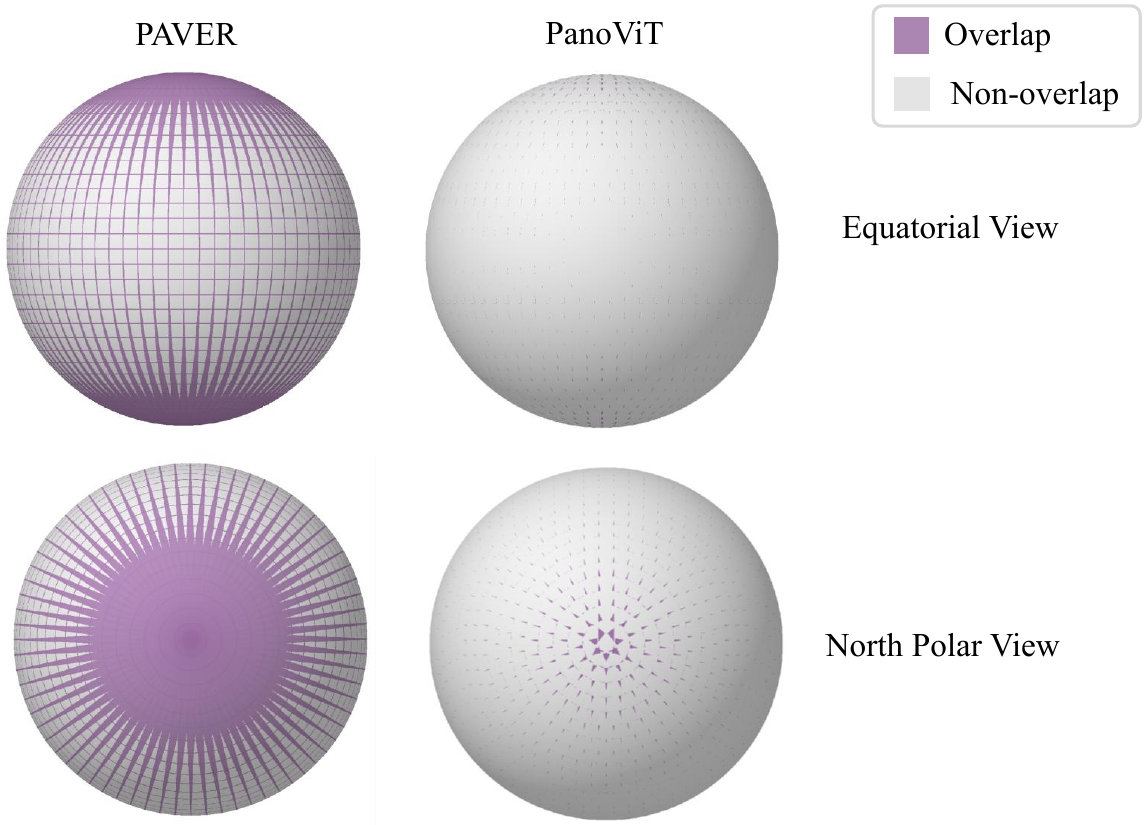}
     \caption{
     Visualization of tangent patches in previous methods (represented by PAVER) and PanoViT (ours).
     Both are computed at a resolution of $504 \times 1008$ with a patch size of $14 \times 14$.
     Purple pixels are sampled by multiple patches.
     }
    \label{fig:patch_overlap}
\end{figure}


Existing methods have addressed these challenges by training or modifying vision foundation models for panoramic images~\cite{li20252da_dir, fan2026more, zhang2022deformable, zhong2025omnisam, ling2023panoswin}. However, we identify two key limitations of existing approaches:


\textbf{i)} Mitigating spatial distortion typically comes at a substantial cost to computational efficiency. Multi-view methods divide an ERP image into multiple views (e.g. cubemap), process each view independently, and merge the resulting predictions~\cite{chou2020vqa360, li2022omnifusion, yuan2026vggt360, eder2020tangentimages}. This increases computational cost according to the number of views and requires additional modules for merging.
Another widely explored approach is to replace square convolution kernel~\cite{fernandez2020corners, tateno2018convfilter, su2017sphereconv, su2019ktn} or ViT patches~\cite{yun2022paver, shen2022panoformer} with tangent patches. This approach is attractive because it can be easily integrated with minimal modifications, while processing a panorama in a single forward pass. However, existing methods change the shape of patches without changing their strides, resulting in severe patch overlap toward the poles. As visualized in Fig.~\ref{fig:patch_overlap}, our analysis reveals that 81.5\% of pixels are sampled multiple times under tangent patch sampling~\cite{yun2022paver}. Considering that ViTs typically employ non-overlapping patches~\cite{dosovitskiy2020vit}, this issue is more problematic in ViT-based architectures than in convolutional neural networks (CNNs).


\textbf{ii)} Positional encoding using spherical coordinates ($\theta, \phi$) cannot fully encode spherical geometry~\cite{li20252da_dir, guo2026panovggt, zhou2025dense360}.
Although spherical coordinates are defined on the sphere, encoding them as two independent values fails to preserve the fixed-radius constraint of spherical geometry~\cite{mai2023sphere2vec, ling2023panoswin}. Consequently, this makes them essentially equivalent to the $(x, y)$ coordinates, treating the spherical surface as a planar image and introducing boundary discontinuities.

\begin{figure}[t]
    \centering
    \includegraphics[width=\linewidth]{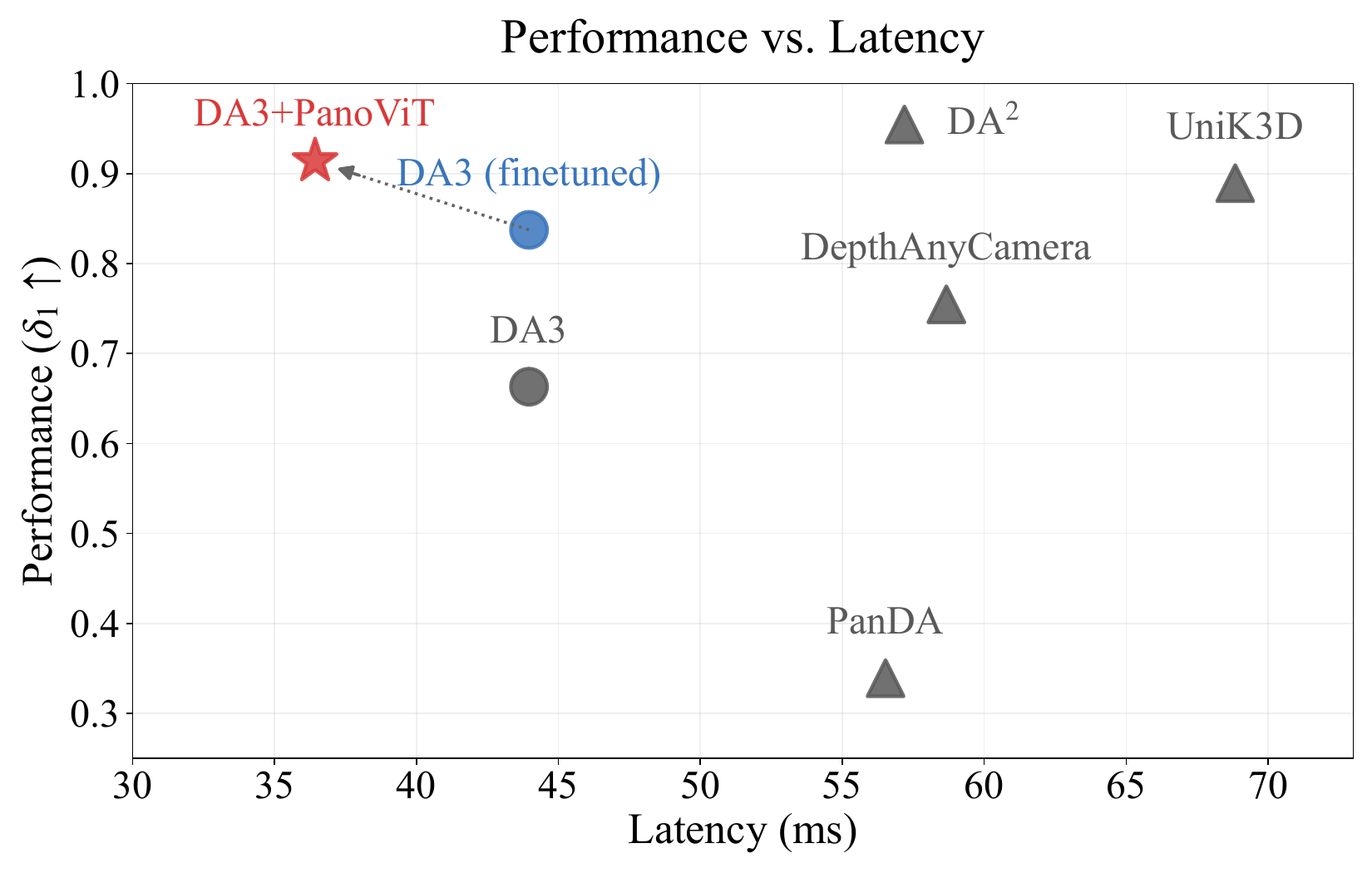}
    \caption{Comparison of inference latency and depth estimation performance on Stanford2D3D. Our method achieves higher accuracy and greater efficiency than finetuned DA3.}
    \label{fig:efficiency}
\end{figure}


To address these two limitations, we introduce PanoViT, an efficient method that incorporates spherical geometry into vision foundation models. Leveraging the ability of recent ViT-based models to handle variable numbers of input tokens, we sample tangent patches with approximately uniform spacing on the sphere. As a result, fewer patches are sampled toward the poles, reducing the number of patches by 36.1\% compared to the previous method~\cite{yun2022paver} and accelerating inference by 1.23$\times$. This minimizes patch overlap from 81.5\% to 1.3\% while processing each image in a single forward pass. Furthermore, we introduce 3D Cartesian $(x, y, z)$ RoPE that adjust to the input resolution. This ensures positional continuity across the spherical surface. We scale the coordinates so that adjacent patch positions differ by one, as in conventional ViT 2D RoPE.


Notably, PanoViT can be broadly applied to ViT architectures across various input resolutions. We experiment on two famous panoramic vision tasks, depth estimation and semantic segmentation with Depth Anything 3~\cite{lin2025da3} and Segment Anything 3~\cite{carion2026sam3}. Experiments demonstrate that PanoViT helps vision foundation models adapt to panoramic images.
Furthermore, its benefits are greater near the poles, where distortion is severe, and at the left and right boundaries of the ERP image, where boundary discontinuity occurs.
Our main contributions are:
\begin{itemize}
    \item We propose PanoViT, which is an efficient plug-and-play method that can apply spherical geometry to vision foundation transformer models.
    \item By using equidistant tangent patch sampling and integrating 3D Cartesian coordinates, we address distortion, boundary discontinuity, and patch overlap.
    \item Extensive experiments on panoramic depth estimation and semantic segmentation demonstrate PanoViT's applicability across different tasks and models.
\end{itemize}

\begin{figure*}[t]
    \centering
    \includegraphics[width=\linewidth]{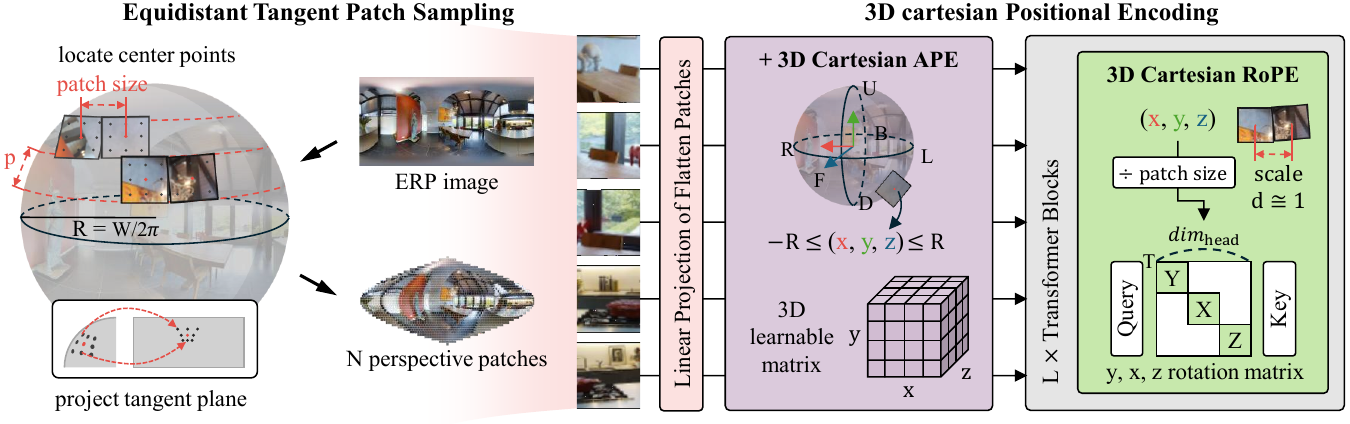}
    \caption{\textbf{Overview of PanoViT.} By sampling tangent patches based on the patch size and field of view (FoV) to minimize overlap, we obtain $N$ patches, with the number of patches varying across latitudes. Similar to how a conventional ViT processes a single image, these $N$ patches are flattened into a sequence of tokens and processed by Transformer blocks, where 3D Cartesian positional encoding is applied.}
    \label{fig:main_figure}
\end{figure*}

\section{Related Work}
\label{sec:related_work}

\noindent\textbf{Vision Transformers} introduced the Transformer architecture to computer vision by dividing images into non-overlapping square patches and processing them as sequence of tokens~\cite{dosovitskiy2020vit}. Since then, numerous ViT-based models have been developed, demonstrating strong performance across various tasks. In particular, ViT-based foundation models, such as Depth Anything 3~\cite{lin2025da3} and Segment Anything Model 3~\cite{carion2026sam3} have shown remarkable generalizability across different domains and datasets. However, as these models are primarily trained on a large number of NFoV images, they suffer from domain shifts when applied to panoramic images.


Since ViTs flatten image patches into a sequence, positional encoding is required to provide information about their original locations. Early ViTs employed learnable 2D absolute positional embeddings (APE)~\cite{dosovitskiy2020vit}, but various approaches have since been studied to represent positional relationships~\cite{shaw2018self}. One widely adopted approach is Rotary Positional Encoding (RoPE)~\cite{su2024roformer, heo2024rotary}, which incorporates relative positional information into attention, encouraging higher attention scores between nearby tokens. These 2D RoPE methods encode the image coordinates $(x,y)$ by either dividing the hidden dimensions equally between the two axes or interleaving them. Positional values increase in increments of one from the left edge to the right edge of the image, introducing a discontinuity at ERP boundary. In contrast, our method uses 3D Cartesian coordinates $(x,y,z)$ to preserve continuity and directly encode spatial relationships on the spherical surface.

%
\noindent\textbf{Panoramic Adaptation of Pretrained Models.} A straightforward approach to adapting pretrained models to panoramic images is to divide an ERP image into multiple perspective views, such as cubemap or tangent images. Most studies have focused on either fusing the predictions from individual views~\cite{chou2020vqa360, eder2020tangentimages, li2022omnifusion} or selecting more suitable perspective views~\cite{yuan2026vggt360}. However, these approaches are computationally expensive and suffer from discontinuities.

Another line of research mitigates spherical distortion by modifying image patch sampling. Initially explored in CNN-based methods~\cite{su2017sphereconv, tateno2018convfilter, zhang2022deformable, fernandez2020corners}, tangent patches were introduced to ViTs by PAVER~\cite{yun2022paver} to reduce spherical distortion at the patch level. However, dense tangent patch sampling can cause substantial overlap toward the poles, leading to redundant computation. SphereNet~\cite{coors2018spherenet} adopts the spiral sampling strategy to distribute sampling points approximately uniformly across the sphere, but this strategy focuses on the distribution of sampling points rather than explicitly minimizing overlap between tangent patches. Several methods~\cite{lee2019spherephd, benny2025sphereuformer, zhang2019orientation} use subdivided icosahedral meshes and perform convolution with mesh-aligned kernels (e.g., triangular or hexagonal kernels). However, these representations are difficult to directly integrate with foundation models pretrained on rectangular image patches.
 
Other studies adapt pretrained models to panoramic images through training strategies, such as distilling depth predictions from perspective-view foundation models~\cite{wang2024danywhere, zhang2024goodsam} and applying sphere-aware data curation~\cite{cao2025panda, li20252da_dir}. In contrast, our method achieves comparable performance by adapting the model architecture to panoramic images while training on a single widely used dataset.


\noindent\textbf{Positional Encoding for Sphere Geometry.} Several studies have introduced spherical positional encodings to incorporate panoramic geometry into Transformer models~\cite{guo2026panovggt, li20252da_dir, zhou2025dense360, yip2026sope}. These approaches use spherical coordinates $(\theta, \phi)$ to represent patch positions, often applying sinusoidal functions or RoPE to each angular component. However, encoding these angles independently does not explicitly preserve the geometric relationships imposed by the spherical surface, and act like $(x, y)$ coordinates.

Some studies represent spherical positions using 3D Cartesian coordinates $(x, y, z)$ to explicitly encode geometric relationships on the sphere~\cite{ling2023panoswin, mai2023sphere2vec, zhong2026se360}. However, these studies directly use unit-sphere coordinates that can introduce a scale mismatch with the positional indices of pretrained ViTs, where adjacent patch positions differ by one. This mismatch may require additional adaptation and does not explicitly account for varying input resolutions.

\section{Method}
\label{sec:method}


Based on conventional ViT architectures, PanoViT modifies patch sampling and positional encoding to incorporate spherical geometry. Following the standard ViT pipeline~\cite{dosovitskiy2020vit}, input images go through patch sampling and adding APE before entering transformer blocks, where attention is applied repeatedly. Overview of our approach is illustrated on Fig.~\ref{fig:main_figure}.

\subsection{Equidistant Tangent Patch Sampling}
\label{sec:equidistant_tangent_patch}



\noindent\textbf{Patch Center Locating.} In ViTs, Conv2D is used to extract $p \times p$ patches in a grid-like manner. As a result, $W/p \times H/p$ patches are generated and flattened into individual transformer tokens. Previous studies on panoramic vision retain these grid-based patch center locations~\cite{yun2022paver}. However, Transformers are inherently capable of processing variable-length token sequences. Unlike existing approaches, we introduce a new patch center locating strategy that places a variable number of patches on the sphere.

First, we define a sphere with radius $R = W/2\pi$, such that its equatorial circumference matches the width of the ERP image. Given the patch size $p$, we compute the angular field of view as $2\theta = 2\arctan(p/2R)$, which determines the vertical spacing between patch centers. Starting from the north pole, we sample latitude bands at intervals of $2\theta$ toward the south pole. 

For each latitude $\lambda$, we calculate the horizontal angular field of view as $2\phi(\lambda) = 2\arctan(p/2R\cos\lambda)$, accounting for the decreasing circumference toward the poles. We then calculate the number of patches in each band and uniformly distribute their centers along the longitude direction with intervals. Consequently, fewer patches are sampled near the poles, while approximately $W/p$ patches are sampled near the equator. By adjusting both the vertical and horizontal spacing according to the patch size and spherical geometry, our method reduces redundant patch overlap while maintaining approximately uniform spacing between patch centers. The detailed procedure is presented in Algorithm~\ref{alg:patch_sampling}.

\begin{algorithm}[t]
\caption{Equidistant patch center locating}
\label{alg:patch_sampling}
\begin{algorithmic}[1]
\Require Panorama width $W$, patch size $P$
\Ensure 3d cartesian patch centers $\mathcal{C} \in \mathbb{R}^{N \times 3}$

\State $R \gets W / 2\pi$
\State $\theta \gets \arctan(P / 2R)$ \Comment{FoV for each patch = $2\theta$}
\State $\mathcal{S} \gets \{(\pi/2, 0)\}$
\State $\lambda \gets \pi/2 - 2\theta$

\While{$\lambda > -\pi/2 + \theta$} \Comment{North pole to south pole}
    \State $\phi \gets \arctan
    \left(P / 2R\cos\lambda\right)$
    \State $n \gets \max(1, \operatorname{round}(\pi/\phi))$
    \State $\Delta\phi \gets 2\pi/n$ \Comment{FoV for each patch = $2\Delta\phi$}

    \For{$i = 0$ to $n-1$}
        \State $\mathcal{S} \gets
        \mathcal{S} \cup \{(\lambda, -\pi+i\Delta\phi)\}$
    \EndFor

    \State $\lambda \gets \lambda - 2\theta$
\EndWhile

\State $\mathcal{S} \gets \mathcal{S} \cup \{(-\pi/2,0)\}$

\State $\mathcal{C} \gets \emptyset$
\ForAll{$(\lambda,\varphi) \in \mathcal{S}$}
    \State Append $ R \begin{bmatrix}
        \sin\lambda \\
        \cos\lambda\sin\varphi \\
        \cos\lambda\cos\varphi
    \end{bmatrix}$ to $\mathcal{C}$
\EndFor

\State \Return $\mathcal{C}$
\end{algorithmic}
\end{algorithm}


\noindent\textbf{Tangent Patch Projection.} Using the obtained $N$ patch centers, we project the pixel values of each $p \times p$ tangent patch, following previous works~\cite{tateno2018convfilter, yun2022paver}. First, we define a tangent plane whose normal vector points from the sphere center to the corresponding patch center. The two basis vectors of the plane are consistently aligned with the directions of increasing latitude and longitude to prevent patches from being flipped. We then compute the coordinates of $p \times p$ sampling points using a grid of offsets, as

{\small\begin{equation}
\Delta u,\Delta v =
\left[
-\frac{p-1}{2},
-\frac{p-3}{2},
\ldots,
\frac{p-3}{2},
\frac{p-1}{2}
\right].
\label{eq:patch_offsets}
\end{equation}

\begin{equation}
\mathbf{t}_{i,j}
=
\mathbf{c}
+
\Delta u_i\mathbf{e}_u
+
\Delta v_j\mathbf{e}_v,
\quad i,j=0,\ldots,p-1
\label{eq:tangent_sampling}
\end{equation}}

where $\mathbf{c}$ is the patch center, $\mathbf{e}_u$ and $\mathbf{e}_v$ are the two basis vectors of the tangent plane, and $\Delta u_i$ and $\Delta v_j$ are the sampling offsets. Next, we project these points onto the spherical surface along the rays from the sphere center:

\begin{equation}
\mathbf{s}_{i,j}
=
R\frac{\mathbf{t}_{i,j}}
{\|\mathbf{t}_{i,j}\|_2}
\label{eq:sphere_projection}
\end{equation}

Finally, we map the sampled points on the sphere to their corresponding locations in the ERP image and obtain pixel values through interpolation. These values fill tangent patches of size $p \times p$. The resulting $N$ tangent patches are flattened and processed as a token sequence. The weights of the original 2D convolution layer can be directly applied to each patch.

\subsection{3D Cartesian Positional Encoding}

Using 2D spherical coordinates for panoramic images introduces discontinuities at the horizontal boundaries. Furthermore, positions near the poles are interpreted as being farther apart than those near the equator, even when their actual spherical distances are similar. This is because the two spherical coordinate values, $\phi$ and $\theta$, do not explicitly encode the fixed-radius constraint, which is essential for spherical geometry. This issue becomes more pronounced in positional encoding methods such as RoPE, where relative positions are determined directly from coordinate differences. Therefore, we aim to address boundary discontinuities and inconsistent distance representations by using 3D Cartesian coordinates.


\noindent\textbf{Absolute Positional Embedding.} In ViTs, 2D absolute positional embeddings (APE) are added to patch tokens after flattening. These embeddings are learnable matrix of size $h \times w \times dim$, where $dim$ is the embedding dimension. For different input resolutions, the positional embeddings are interpolated according to the patch positions. We simply extend the pretrained APE matrix by adding a $z$ dimension, allowing the 3D Cartesian coordinates of each patch to be used to retrieve positional embeddings through 3D interpolation. After APE is added to the patch features, they are passed to the Transformer blocks.


\noindent\textbf{Rotary Positional Embedding} has been widely adopted in recent vision models as 2D RoPE. In 2D RoPE, $(h, w)$ positions are assigned to patches in a grid-like arrangement, increasing by one along the horizontal and vertical directions. These positions are then used to rotate the query and key vectors in the attention mechanism. One advantage of RoPE is its extrapolation capability, allowing it to represent varying input resolutions. Leveraging this property, we use patch center points defined on a sphere with radius $R = W/2\pi$ instead of a unit sphere, and scale their coordinates so that adjacent patch positions differ by approximately one. Since our 3D patch centers are designed to be spaced approximately one patch size apart, we simply divide all coordinates by the patch size $p$.

\begin{equation}
    \mathbf{p}_i^{\mathrm{RoPE}}
    = \frac{\mathbf{c}_i}{p}
    = \frac{1}{p}(x_i, y_i, z_i).
    \label{eq:rope_scaling}
\end{equation}


In conventional 2D RoPE, the dimension of each attention head is divided into two parts, with the height ($h$) and width ($w$) positions rotated using the same frequency bands. To incorporate 3D Cartesian coordinates, we instead divide the dimension into three parts and assign the coordinates in the order of $y$, $x$, and $z$, following the original $h$ to $w$ ordering by placing the vertical component $y$ first. The same frequency bands are assigned to each part.

{\small\begin{equation}
\mathbf{R}_{y,x,z}^{3D}
= \operatorname{diag}\big(
\mathbf{R}(y), \mathbf{R}(x), \mathbf{R}(z)
\big), \quad
\label{eq:3d_rope}
\end{equation}}

{\small\begin{equation}
\begin{aligned}
\mathbf{R}(a)
&= \operatorname{diag}\Bigg(
\begin{bmatrix}
\cos(a\omega_1) & -\sin(a\omega_1)\\
\sin(a\omega_1) & \cos(a\omega_1)
\end{bmatrix},\\
&\qquad \ldots,
\begin{bmatrix}
\cos(a\omega_m) & -\sin(a\omega_m)\\
\sin(a\omega_m) & \cos(a\omega_m)
\end{bmatrix}
\Bigg).
\end{aligned}
\end{equation}}

\subsection{Implementation on Vision Foundation Models}

\textbf{Dense Prediction.} In each Transformer block, attention is performed using 3D RoPE, while the remaining components retain the original architecture of foundation model. However, models for dense prediction tasks may include convolution-based upsampling and fusion modules after the Transformer blocks. Since convolutional layers cannot directly process variable-length token sequences, we interpolate the $N$ token features back into an ERP grid, just before dense prediction. For each ERP position, we compute a weighted average of the four nearest token features, considering horizontal continuity. In SAM3, an FPN layer is placed before the DETR encoder. We retain the original transposed convolution layers and modify only the final $3\times3$ convolution layer to use eight neighboring tokens on the sphere and itself. This allows us to pass a variable number of tangent tokens to the DETR encoder.


\begin{table*}[t]
\centering
\caption{Quantitative comparison of depth estimation on Stanford2D3D and Structured3D.
Top: Stanford2D3D results are from DA$^2$~\cite{li20252da_dir},
while Structured3D results are obtained through our own evaluation.
Bottom: We compare the original Depth Anything 3 (DA3), its finetuned version, and DA3 adapted with PanoViT.
$\Delta$ row indicates the percentage change from finetuned DA3 to PanoViT. Median alignment is used by default. $^\dagger$: Evaluated using metric depth without alignment. \colorbox{orange!30}{Orange} highlights DA3 comparisons, \textbf{bold} and \underline{underline} indicate the best and second-best results, respectively. M: Matterport3D, STR: Structured3D}
\label{tab:depth_comparison}

\footnotesize
\setlength{\tabcolsep}{3pt}
\renewcommand{\arraystretch}{1.15}

\begin{tabularx}{\textwidth}{
    @{}
    >{\hsize=1.5\hsize\raggedright\arraybackslash}X
    >{\hsize=1.3\hsize\raggedright\arraybackslash}X
    *{8}{>{\hsize=0.9\hsize\centering\arraybackslash}X}
    @{}
}
\toprule
\multirow{2}{*}{Method} &
\multirow{2}{*}{Train Dataset} &
\multicolumn{4}{c}{Stanford2D3D} &
\multicolumn{4}{c}{Structured3D} \\
\cmidrule(lr){3-6} \cmidrule(lr){7-10}

& & AbsRel $\downarrow$ & RMSE $\downarrow$
& $\delta_1 \uparrow$ & $\delta_2 \uparrow$
& AbsRel $\downarrow$ & RMSE $\downarrow$
& $\delta_1 \uparrow$ & $\delta_2 \uparrow$ \\

\midrule

PanDA & STR+Panoramas & 0.4844 & 0.5306 & 0.3392 & 0.5133 & 0.2612 & 0.5914 & 0.5379 & 0.8078 \\
DepthAnyCamera$^\dagger$ & Perspectives & 0.1526 & 0.2280 & 0.7547 & 0.8542 & 0.3947 & 0.3265 & 0.4874 & 0.7969 \\
UniK3D & STR+Panoramas & 0.1131 & \underline{0.1972} & 0.8894 & 0.9533 & 0.1666 & 0.2881 & 0.8516 & 0.9655 \\
DA$^2$ & STR+Perspectives & \textbf{0.0723} & \textbf{0.1400} & \textbf{0.9545} & \textbf{0.9838} & \textbf{0.0849} & \textbf{0.1650} & \textbf{0.9539} & \textbf{0.9860} \\
\midrule

DA3 &  & 0.2352& 0.5549 & 0.6631 & 0.9003 & 0.2801 & 0.4111 & 0.5763 & 0.8652 \\
DA3 (Finetuned) & M & \cellcolor{orange!15}0.1306 & \cellcolor{orange!15}0.4004 & \cellcolor{orange!15}0.8374 & \cellcolor{orange!15}0.9482 & \cellcolor{orange!15}0.1242 & \cellcolor{orange!15}0.2592 & \cellcolor{orange!15}0.9177 & \cellcolor{orange!15}0.9668 \\
DA3 + PanoViT & M & \cellcolor{orange!30}\underline{0.0970} & \cellcolor{orange!30}0.3621 & \cellcolor{orange!30}\underline{0.9138} & \cellcolor{orange!30}\underline{0.9749} & \cellcolor{orange!30}\underline{0.1151} & \cellcolor{orange!30}\underline{0.2480} & \cellcolor{orange!30}\underline{0.9217} & \cellcolor{orange!30}\underline{0.9676} \\

\rowcolor{gray!15}
$\Delta$ &  & -25.73\% & -9.57\% & +9.12\% & +2.82\% & -7.33\% & -4.32\% & +0.44\% & +0.08\% \\

\bottomrule
\end{tabularx}
\end{table*}



\begin{table*}[t]
\centering
\caption{Quantitative comparison of semantic segmentation on Stanford2D3D and Structured3D. \colorbox{orange!30}{Orange} highlights SAM3 comparisons.}
\label{tab:seg_comparison}

\footnotesize
\setlength{\tabcolsep}{4pt}
\renewcommand{\arraystretch}{1.15}

\begin{tabularx}{\textwidth}{
    @{}
    >{\raggedright\arraybackslash}p{3.0cm}
    >{\raggedright\arraybackslash}p{2.0cm}
    *{6}{>{\centering\arraybackslash}X}
    @{}
}
\toprule
\multirow{2}{*}{Method} &
\multirow{2}{*}{Train Dataset} &
\multicolumn{3}{c}{Stanford2D3D} &
\multicolumn{3}{c}{Structured3D} \\
\cmidrule(lr){3-5} \cmidrule(lr){6-8}

& & mIoU $\uparrow$ & mAcc $\uparrow$ & pixel Acc $\uparrow$ 
& mIoU $\uparrow$ & mAcc $\uparrow$ & pixel Acc $\uparrow$ \\

\midrule

SAM3 &  & \cellcolor{orange!15}0.4067 & \cellcolor{orange!30}0.5529 & 0.5325 & 0.1706 & \cellcolor{orange!30}0.4262 & 0.7142 \\
SAM3 (Finetuned) & M & 0.3916 & 0.4733 & \cellcolor{orange!15}0.7070 & \cellcolor{orange!15}0.1756 & 0.3474 & \cellcolor{orange!15}0.7438 \\
SAM3 + PanoViT & M & \cellcolor{orange!30}0.4258 & \cellcolor{orange!15}0.5161 & \cellcolor{orange!30}0.7625 & \cellcolor{orange!30}0.1936 & \cellcolor{orange!15}0.4065 & \cellcolor{orange!30}0.7515 \\

\rowcolor{gray!15}
$\Delta$ &  & +8.73\% & +9.04\% & +7.85\% & +10.25\% & +17.01\% & +1.04\% \\

\bottomrule
\end{tabularx}

\end{table*}


\begin{figure}[t]
    \centering
    \includegraphics[width=\linewidth]{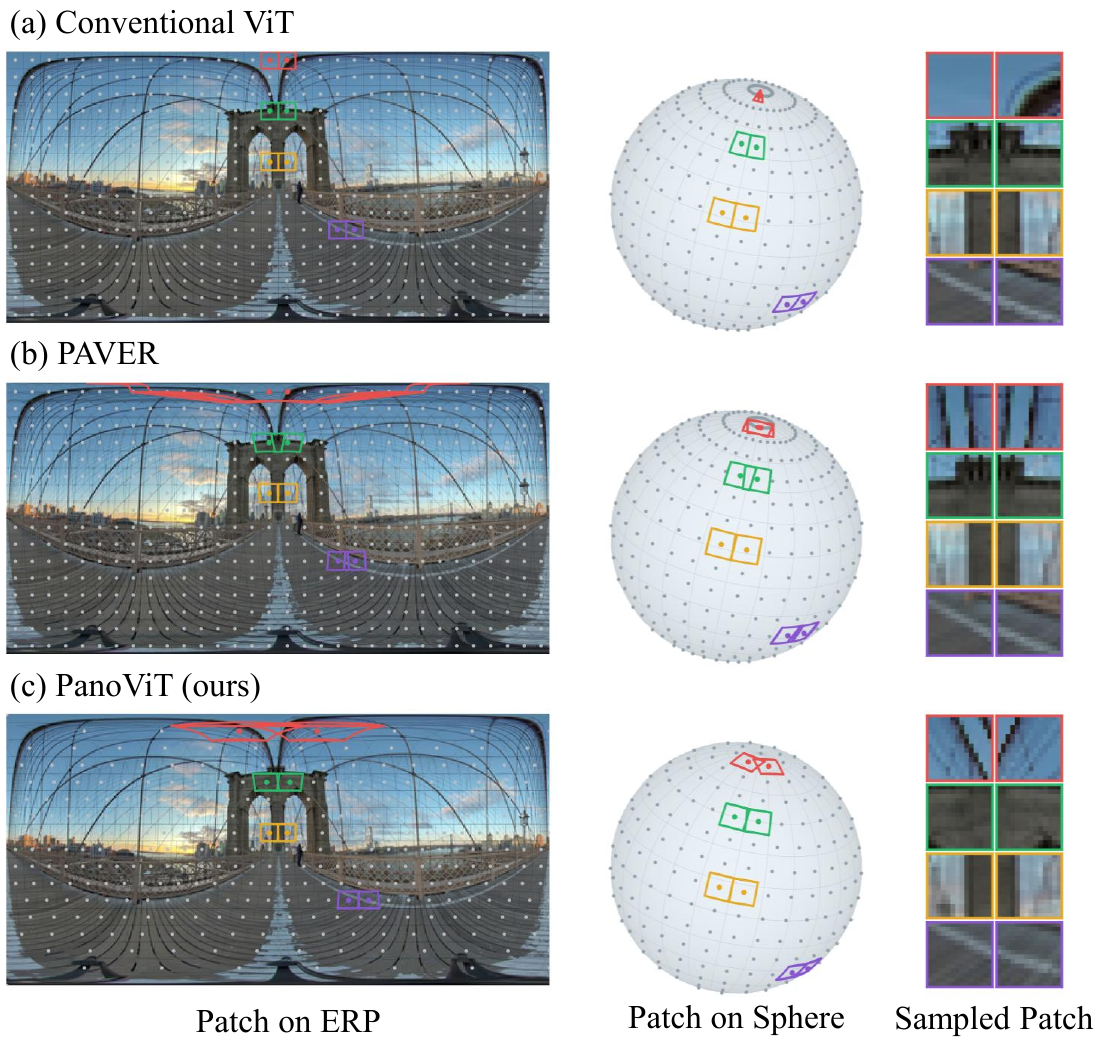}
    \caption{Visualization of four pairs of adjacent patches at different positions, with matching colors indicating each pair. The columns show patch locations on the ERP, their spherical representations, and sampled pixel values, respectively. Each dot represents a patch sampling point. A resolution of $224 \times 448$ is used for clarity.}
    \label{fig:patch_qual}
\end{figure}

\section{Experiments}
\label{sec:experiments}


\textbf{Baseline Models \& Tasks.} We conduct experiments on two well-known panoramic vision tasks: depth estimation and semantic segmentation. For each task, we apply PanoViT to Depth Anything 3(DA3)~\cite{lin2025da3} and Segment Anything 3(SAM3)~\cite{carion2026sam3}, respectively, which are two different vision foundation models based on ViTs. DA3 employs a DINOv2~\cite{oquab2023dinov2}-based ViT backbone with both APE and 2D RoPE, followed by a Dual-DPT head for dense prediction. SAM3 combines a ViT-based image encoder with a text encoder and a DETR-based detector for promptable segmentation, also utilizing both APE and 2D RoPE. Our goal is to outperform their directly finetuned counterparts.


\noindent\textbf{Datasets.} We use Stanford2D3D-S~\cite{armeni2017stanford} and Structured3D~\cite{zheng2020structured3d} to evaluate both panoramic depth estimation and semantic segmentation. Following previous evaluation protocols, we evaluate depth estimation and semantic segmentation on all three folds of Stanford2D3D-S. For Structured3D, we use the predefined training, validation, and test splits. To evaluate cross-dataset generalization, we train our models on the Matterport3D~\cite{chang2017matterport3d} training set. For semantic segmentation, we use the 360FV-Matterport~\cite{teng2024360bev} version.


\noindent\textbf{Implementation Details.} During train and inference, we use input resolutions of $504 \times 1008$ for DA3 and SAM3, following configuration of foundation models. For the fair comparison with previous studies, we evaluate all models at a resolution of $512 \times 1024$. The patch sizes are $14 \times 14$ for both DA3 and SAM3. For depth estimation, both DA3 and finetuned DA3 are evaluated using median-based scale alignment. We train the models for 50 epochs on Matterport3D~\cite{chang2017matterport3d, teng2024360bev} and select the best validation checkpoint. For semantic segmentation with SAM3, we provide semantic class names as text prompts and aggregate the predicted instance masks into a single semantic map based on their confidence scores. For both tasks, all layers were trained with full finetuning, except for the SAM3 text encoder. All experiments are conducted using NVIDIA RTX PRO 5000 Blackwell and RTX 6000 Ada GPUs. 

\subsection{Analysis of Patch Overlap}

In this section, we analyze the effect of equidistant tangent patch sampling on patch overlap. A previous method~\cite{yun2022paver} that employs tangent patch sampling while preserving the original ViT patch spacing results in 81.5\% pixel overlap, including repeated overlaps. In contrast, our method reduces the overlap to 1.3\%, with 1.1\% uncovered regions. These values are calculated at an evaluation resolution of $1008 \times 504$ with a patch size of $14 \times 14$, and they vary with resolution. While the overlap ratio of the conventional method remains relatively consistent across different resolutions, both overlap and gaps decrease in our method as the resolution increases. (See~\ref{supp:resolution_analysis} for more detail.)

Fig.~\ref{fig:patch_qual} compares three ERP patch sampling strategies by visualizing four pairs of adjacent patches at different positions. In (a), conventional ViT sampling produces patches that cover progressively smaller FoV toward the poles, resulting in visible distortion within the sampled patches. In (b), PAVER~\cite{yun2022paver} alleviates distortion through tangent patches, but the patch centers become increasingly close toward the poles, causing substantial redundancy in the sampled pixel values. In contrast, (c) shows that our method maintains approximately uniform spacing between patch centers even near the poles, producing tangent patches that connect with minimal overlap.

\subsection{Quantitative Results}

Our main experiments compare conventionally finetuned baselines with models finetuned using PanoViT. As shown in Tables~\ref{tab:depth_comparison} and ~\ref{tab:seg_comparison}, applying PanoViT consistently improves performance over conventional finetuning. For depth estimation, improvements are observed across multiple metrics, with the largest improvement is 25.73\% decrease in AbsRel($\downarrow$). Semantic segmentation achieves comparable or slightly improved performance. We attribute this to the class-averaging nature of mIoU and mAcc, which may underrepresent improvements in large regions affected by severe distortion. In contrast, relatively larger improvements are observed in pixel accuracy. (See ~\ref{supp:detailed_quant} for more analysis.)


Furthermore, PanoViT achieves comparable performance to zero-shot panoramic depth estimation methods trained on multiple datasets~\cite{li20252da_dir, cao2025panda, guo2025anycam, piccinelli2025unik3d}. These results demonstrate effectiveness of PanoViT in adapting vision foundation models to panoramic images while preserving their capabilities with limited training data.


These performance improvements are even more evident in the latitude-wise and seam-region evaluations.
Tables~\ref{tab:latitude_depth} and~\ref{tab:latitude_segmentation} compare the finetuned baseline and PanoViT across three latitude ranges divided into 30 degree intervals and the seam region covering the outermost 15 degrees on each side.
For both depth estimation and semantic segmentation, performance gains increase at higher latitudes, where distortion is more severe, compared to regions near the equator. Relatively large improvements are also observed in the seam region. These results suggest that PanoViT improves performance by mitigating spherical distortion and boundary discontinuity.


\begin{table}[t]
\centering
\caption{AbsRel ($\downarrow$) across different absolute latitude and longitude ranges. The seam region covers the outermost $15^\circ$ on each side of the longitude range. The results on Stanford2D3D and Structured3D are combined using a weighted average.}
\label{tab:latitude_depth}

\footnotesize
\setlength{\tabcolsep}{3pt}
\renewcommand{\arraystretch}{1.15}

\begin{tabularx}{\linewidth}{
    @{}
    >{\raggedright\arraybackslash}p{1.2cm}
    *{4}{>{\centering\arraybackslash}X}
    @{}
}
\toprule
Method
& $0^\circ$--$30^\circ$
& $30^\circ$--$60^\circ$
& $60^\circ$--$90^\circ$
& Seam \\
\midrule

DA3 & 0.1460 & 0.1161 & 0.1042 & 0.1332 \\
PanoViT  & 0.1465 & 0.0966 & 0.0900 & 0.1025 \\

\rowcolor{gray!15}
$\Delta$ & +0.39\% & -16.81\% & -13.66\% & -23.05\% \\

\bottomrule
\end{tabularx}
\end{table}

\begin{table}[t]
\centering
\caption{Pixel accuracy ($\uparrow$) across different absolute latitude and longitude ranges. The seam region covers the outermost $15^\circ$ on each side of the longitude range. The results on Stanford2D3D and Structured3D are combined using a weighted average.}
\label{tab:latitude_segmentation}

\footnotesize
\setlength{\tabcolsep}{3pt}
\renewcommand{\arraystretch}{1.15}

\begin{tabularx}{\linewidth}{
    @{}
    >{\raggedright\arraybackslash}p{1.2cm}
    *{4}{>{\centering\arraybackslash}X}
    @{}
}
\toprule
Method
& $0^\circ$--$30^\circ$
& $30^\circ$--$60^\circ$
& $60^\circ$--$90^\circ$
& Seam \\
\midrule

SAM3 & 0.6663 & 0.7290 & 0.8152 & 0.7376 \\
PanoViT & 0.6678 & 0.7316 & 0.8402 & 0.7515 \\

\rowcolor{gray!15}
$\Delta$ & +0.23\% & +0.36\% & +3.07\% & +1.89\% \\

\bottomrule
\end{tabularx}
\end{table}


\subsection{Comparison of Efficiency}


Equidistant tangent patch sampling (Section~\ref{sec:equidistant_tangent_patch}) reduces the number of patches processed by the ViT. Table~\ref{tab:efficiency} reports the number of patches, GPU inference time, and peak memory usage. Since DA3 and SAM3 use the same input resolution and patch size, both have the same number of patches, which is reduced from 2,592 to 1,656 (36.1\%) with PanoViT. Across DA3 and SAM3, PanoViT achieves an average inference speedup of 1.23$\times$. Furthermore, as shown in Figure 2, PanoViT achieves comparable performance to other zero-shot models while offering faster inference. However, for SAM3, the additional convolutional operations and feature transformations increase memory usage, preventing the reduction in patch count from translating into lower GPU memory consumption.

\subsection{Ablation Study}


In the ablation study, we evaluate the individual contributions of each PanoViT component and examine how they affect overall performance. To compare previous tangent patch sampling~\cite{yun2022paver} and 3D Cartesian RoPE~\cite{ling2023panoswin, mai2023sphere2vec, zhong2026se360} methods under the same conditions, we separate tangent patch sampling from equidistant sampling and evaluate 3D RoPE using unit-sphere coordinates. This allows us to isolate the effects of distortion reduction, patch overlap reduction, and resolution-aware positional encoding.

As shown in Table~\ref{tab:ablation}, each component contributes to the overall performance improvement. Interestingly, applying tangent patches alone, without adjusting the sampling stride, results in worse performance than the finetuned baseline. This provides empirical evidence for the oversampling issue in ViTs discussed in the Introduction (Section~\ref{sec:introduction}). However, introducing equidistant sampling substantially improves performance, demonstrating the importance of patch center placement beyond simply reducing distortion within individual patches. Furthermore, applying 3D Cartesian RoPE provides additional improvements, indicating the benefit of incorporating spherical geometry into positional encoding. Notably, using unit-sphere coordinates results in lower performance than both conventional 2D RoPE and our resolution-aware 3D RoPE, highlighting the importance of aligning the positional scale with that of the pretrained ViT. Overall, these results demonstrate that the proposed components complement each other in effectively adapting pretrained ViTs to panoramic images.


\begin{table}[t]
\centering
\caption{Comparison of computational efficiency. }
\label{tab:efficiency}

\footnotesize
\setlength{\tabcolsep}{4pt}
\renewcommand{\arraystretch}{1.15}

\begin{tabularx}{\linewidth}{
    @{}
    >{\raggedright\arraybackslash}X
    ccc
    @{}
}
\toprule
Method & Patch \# & Time (ms) $\downarrow$ & Memory (GiB) $\downarrow$ \\
\midrule

DA3            & 2592 & 43.96 & 9.98 \\
DA3 + PanoViT  & \textbf{1656} & \textbf{36.43} & \textbf{8.73} \\

\midrule

SAM3           & 2592 & 79.54 & \textbf{4.16} \\
SAM3 + PanoViT & \textbf{1656} & \textbf{64.42} & 4.35 \\

\bottomrule
\end{tabularx}
\end{table}


\begin{table}[t]
\centering
\caption{Ablation study on Stanford2D3D depth estimation.}
\label{tab:ablation}
\footnotesize
\renewcommand{\arraystretch}{1.2}
\setlength{\tabcolsep}{4pt}

\begin{tabularx}{\linewidth}{
    >{\centering\arraybackslash}X
    >{\centering\arraybackslash}X
    >{\centering\arraybackslash}X
    |>{\centering\arraybackslash}X
    >{\centering\arraybackslash}X
}
\toprule
Tangent & Equidistant & 3D PE &
\multirow{2}{*}{AbsRel $\downarrow$} &
\multirow{2}{*}{$\delta_1 \uparrow$} \\
Patch & Sampling & $(y,x,z)$ & & \\
\midrule

  &   &   & 0.1306 & 0.8374 \\
\checkmark &   &   & 0.1496 & 0.7853 \\
\checkmark & \checkmark &   & 0.1071 & 0.8904 \\
\checkmark & \checkmark & Unit Sphere & 0.1158 & 0.8833 \\
\checkmark & \checkmark & \checkmark & \textbf{0.0970} & \textbf{0.9138} \\
\bottomrule
\end{tabularx}
\end{table}

\begin{figure*}[t]
    \centering
    \includegraphics[width=\linewidth]{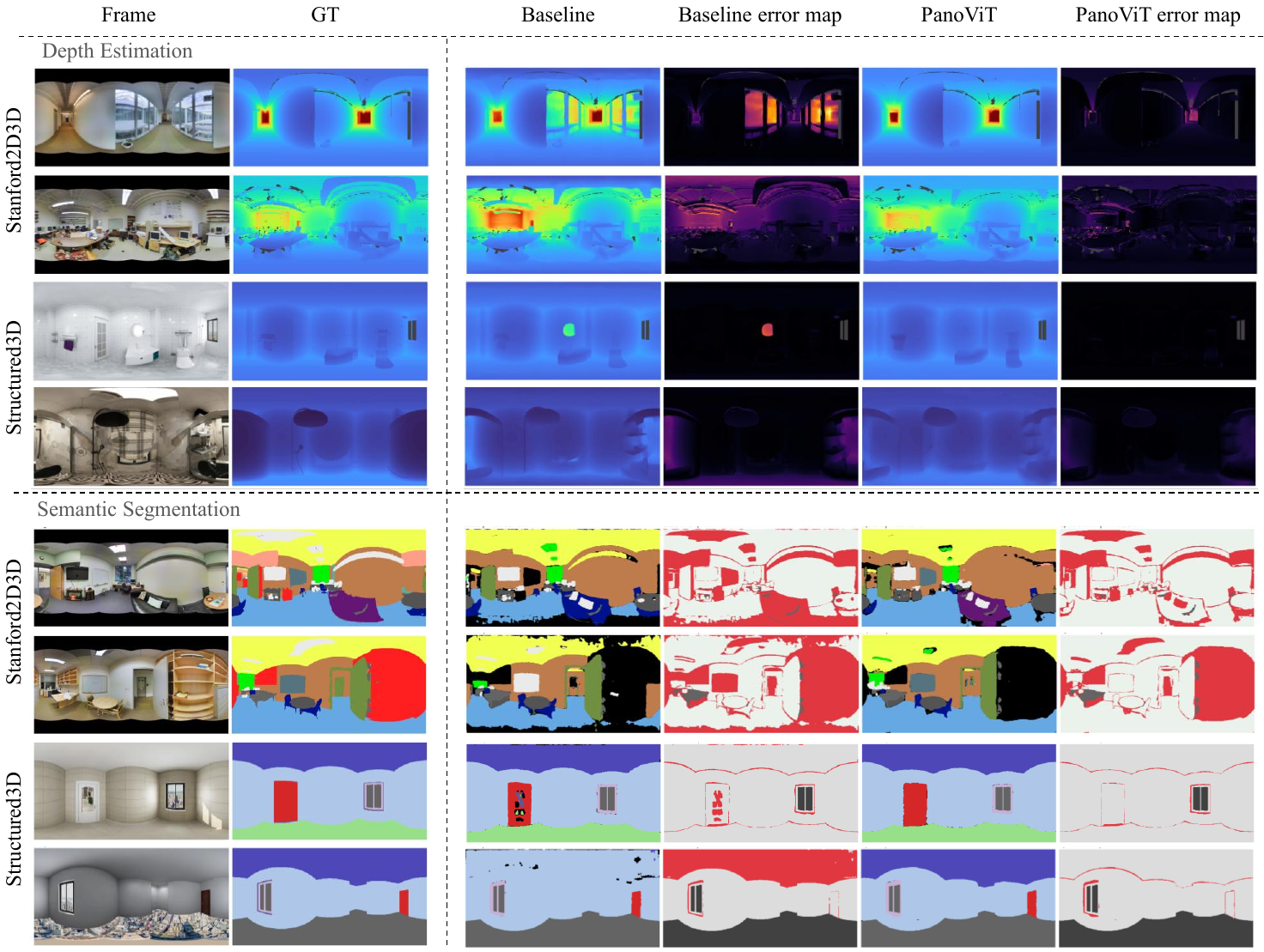}
    \caption{Qualitative comparison of the baselines (DA3 and SAM3) and PanoViT. The top and bottom rows show depth estimation and semantic segmentation results, respectively, alongside their error maps. In segmentation, red and light gray indicate incorrect and correct predictions, respectively, while black indicates unassigned pixels.}
    \label{fig:qualitative}
\end{figure*}

\subsection{Qualitative Results}

Fig.~\ref{fig:qualitative} presents qualitative results for depth estimation and semantic segmentation, comparing the finetuned DA3 and SAM3 with PanoViT. For depth estimation, PanoViT performs particularly well in high-latitude regions, such as ceilings and floors, as well as on challenging surfaces such as windows and mirrors. For semantic segmentation, PanoViT produces cleaner predictions for ceilings and floors. These observations are consistent with our quantitative results, which demonstrate improved performance in high-latitude regions where spherical distortion is more severe.

\section{Limitations}


Although our experimental results demonstrate the effectiveness of PanoViT, several limitations remain. First, replacing the original 2D positional encoding with 3D positional encoding introduces an additional adaptation cost for pretrained vision foundation models. While PanoViT achieves better performance than the fine-tuned baseline, more effective training strategies for adapting pretrained positional encoding could be further explored. Second, reducing patch overlap while maintaining square patches inevitably introduces small gaps between adjacent patches.

\section{Conclusion}
\label{sec:conclusion}


We introduce PanoViT, an efficient, plug-and-play method that mitigates spherical distortion and boundary discontinuity in 360° panoramic images. PanoViT reduces patch overlap near the poles through equidistant tangent patch sampling, reducing the number of patches by 36.1\%. Furthermore, resolution-aware 3D Cartesian positional encoding enables vision foundation models to better capture spherical geometry. Experiments on panoramic depth estimation and semantic segmentation demonstrate that PanoViT outperforms conventional fine-tuning with an average inference speedup of 1.23$\times$, particularly improving performance in high-latitude regions. Our findings suggest that the variable-length token processing capability of ViTs can be extended to different geometries, enabling broader applications.

\clearpage

\section{LLM Usage Statement}

GPT-6.1 Sol was used for grammar correction and language refinement. Codex was used for drafting code, code review, and writing Bash scripts. AI tools were also used to search for related literature and create visualization figures (Figures ~\ref{fig:patch_overlap} and ~\ref{fig:patch_qual}). All research ideas and method implementations were developed by the authors.

{
    \small
    \bibliographystyle{ieeenat_fullname}
    \bibliography{main}
}

\clearpage
\setcounter{page}{1}

\maketitlesupplementary

\begin{table}[t]
\centering
\caption{Class-wise Accuracy (\%) on Stanford2D3D. Sorted by performance improvement between SAM3 and PanoViT.}
\label{tab:class_stanford}
\small

\begin{tabularx}{\linewidth}{l *{3}{>{\centering\arraybackslash}X}}
\toprule
Class & SAM3 & SAM3 (FT) & PanoViT \\
\midrule
\textbf{Floor}   & \textbf{0.4430} & \textbf{0.7822} & \textbf{0.9150} \\
\textbf{Ceiling} & \textbf{0.5192} & \textbf{0.8484} & \textbf{0.9341} \\
Door & 0.5066 & 0.6567 & 0.7203 \\
Clutter & 0.0819 & 0.2869 & 0.2555 \\
Table   & 0.6743 & 0.7853 & 0.7394 \\
Chair & 0.7743 & 0.7669 & 0.8233 \\
Wall    & 0.8219 & 0.8988 & 0.8587 \\
Beam & 0.1656 & 0.0005 & 0.0549 \\
Window  & 0.7748 & 0.7400 & 0.6416 \\
Sofa   & 0.6323 & 0.3711 & 0.4864 \\
Column & 0.5017 & 0.0010 & 0.0400 \\
Board & 0.7661 & 0.0149 & 0.2402 \\
Bookcase & 0.5262 & 0.0005 & 0.0000 \\

\midrule
mAcc    & 0.5529 & 0.4733 & 0.5161 \\
\bottomrule
\end{tabularx}
\end{table}

\section{Additional Experimental Results}

\subsection{Detailed Quantitative Results}
\label{supp:detailed_quant}


Table~\ref{tab:class_stanford} presents class-wise accuracy results for semantic segmentation on Stanford2D3D. As shown in the main results (Table~\ref{tab:seg_comparison}), PanoViT achieves no improvement over zero-shot SAM3 in mAcc, which averages accuracy across classes, but shows a clear improvement in pixel accuracy. To investigate this difference, we analyze class-wise performance and observe considerable variations across classes. Notably, accuracy improves substantially for floor (0.4430 to 0.9150) and ceiling (0.5192 to 0.9341), which occupy large areas and are often affected by severe spherical distortion. These findings are consistent with our qualitative results and further support our analysis that PanoViT's performance gains primarily stem from mitigating spherical distortion.


Table~\ref{tab:fold_results} presents fold-wise results for depth estimation and semantic segmentation on Stanford2D3D. PanoViT consistently outperforms the directly finetuned baselines across all folds in both tasks.

\begin{figure}
    \centering
    \includegraphics[width=\linewidth]{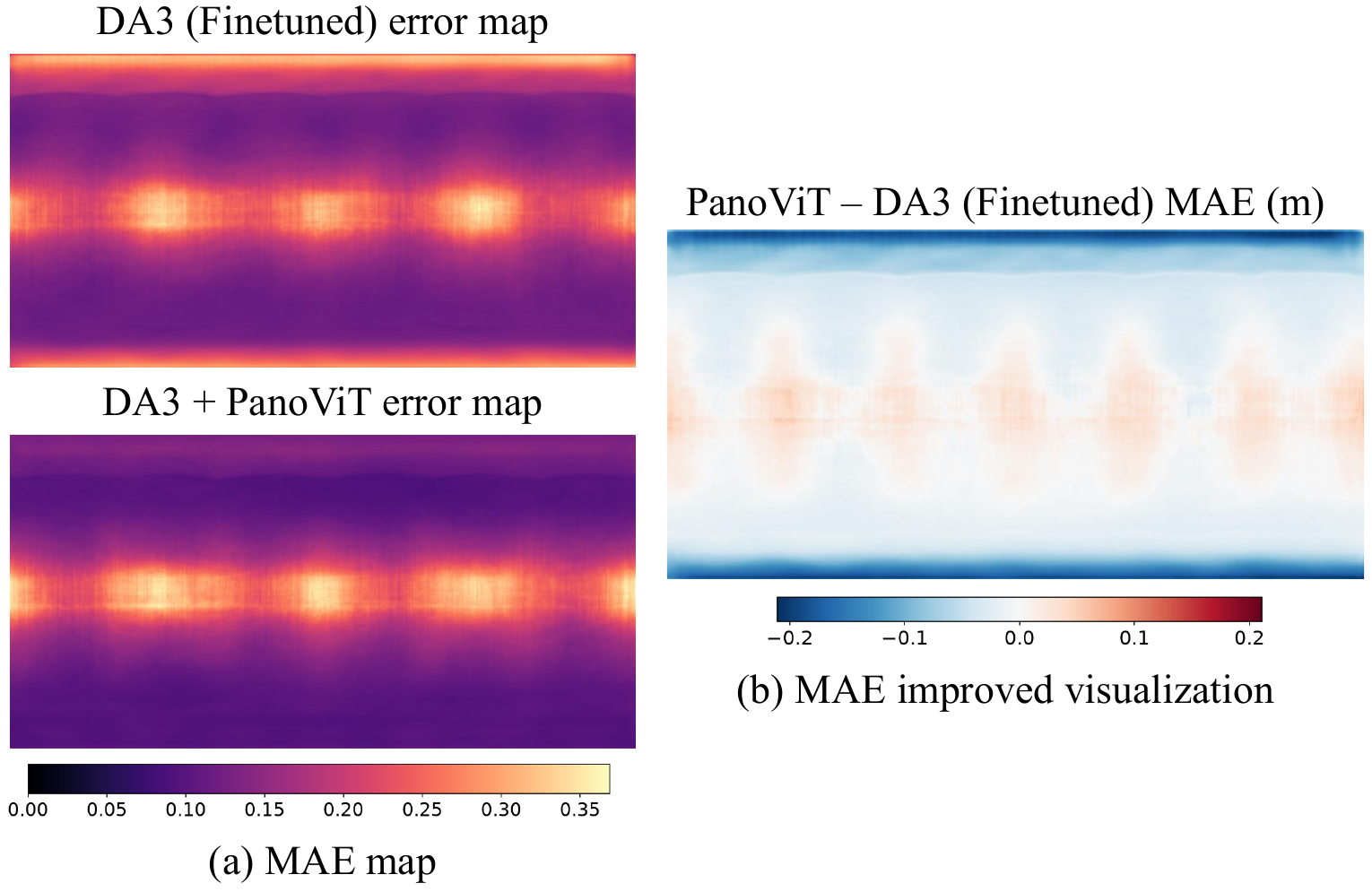}
    \caption{Pixel-wise mean absolute error (MAE) visualization for depth estimation on Stanford2D3D and Structured3D. (a) MAE maps of the finetuned DA3 baseline and PanoViT. (b) MAE reduction achieved by PanoViT relative to the baseline.}
    \label{fig:MAE_comparison}
\end{figure}

\subsection{Matched Patch Counts}
\label{supp:match_patch_count}


In the main results(Tables~\ref{tab:depth_comparison} and ~\ref{tab:seg_comparison}), we compared PanoViT, which uses 36.1\% fewer patches than the baseline. Then, how does performance change when both models are trained with nearly identical patch counts? We increase PanoViT's input resolution to $630 \times 1260$ in training and inference, resulting in 2,589 patches, only three fewer than the baseline's 2,592 patches. The resolution is chosen to be divisible by the patch size of 14. All models are evaluated at $512 \times 1024$. As shown in Table~\ref{tab:matched_patches}, PanoViT generally achieves better performance with nearly identical patch counts. This demonstrates the extent to which PanoViT can improve performance under a similar computational budget.

\subsection{Visualization of Pixel-wise Improvement}


Table~\ref{tab:latitude_depth} demonstrates that PanoViT's performance improvements in depth estimation are primarily observed in high-latitude regions and near the ERP seam. Figure~\ref{fig:MAE_comparison} extends this analysis by visualizing the improvements at the pixel level. In Fig.~\ref{fig:MAE_comparison} (a), the finetuned DA3 baseline exhibits high errors in both equatorial and high-latitude regions, whereas PanoViT shows high errors mainly near the equator. This difference becomes more evident in Fig.~\ref{fig:MAE_comparison} (b), which visualizes the MAE reduction between the two models. Blue indicates improved performance, while red indicates degraded performance. Notably, dark blue regions are concentrated at high latitudes, further supporting the findings in Table~\ref{tab:latitude_depth}.


\begin{table*}[t]
\centering
\caption{Fold-wise evaluation results on Stanford2D3D.
Best results are highlighted in \textbf{bold}.}
\label{tab:fold_results}
\small
\setlength{\tabcolsep}{5pt}

\begin{tabularx}{\linewidth}{
    @{}l*{8}{>{\centering\arraybackslash}X}@{}
}
\toprule
& \multicolumn{2}{c}{Fold 1}
& \multicolumn{2}{c}{Fold 2}
& \multicolumn{2}{c}{Fold 3}
& \multicolumn{2}{c}{Overall} \\
\cmidrule(lr){2-3}
\cmidrule(lr){4-5}
\cmidrule(lr){6-7}
\cmidrule(lr){8-9}

Method
& AbsRel $\downarrow$ & $\delta_1 \uparrow$
& AbsRel $\downarrow$ & $\delta_1 \uparrow$
& AbsRel $\downarrow$ & $\delta_1 \uparrow$
& AbsRel $\downarrow$ & $\delta_1 \uparrow$ \\
\midrule

\multicolumn{9}{l}{\textit{Depth Estimation}} \\

DA3
& 0.2237 & 0.6929
& 0.2448 & 0.6542
& 0.2330 & 0.6502
& 0.2352 & 0.6631 \\

DA3 (Finetuned)
& 0.1237 & 0.8393
& 0.1363 & 0.8310
& 0.1292 & 0.8434
& 0.1306 & 0.8374 \\

DA3 + PanoViT
& \textbf{0.0963} & \textbf{0.9128}
& \textbf{0.1058} & \textbf{0.9055}
& \textbf{0.0874} & \textbf{0.9240}
& \textbf{0.0970} & \textbf{0.9138} \\

\midrule

Method
& mIoU $\uparrow$ & \mbox{Pixel Acc. $\uparrow$}
& mIoU $\uparrow$ & \mbox{Pixel Acc. $\uparrow$}
& mIoU $\uparrow$ & \mbox{Pixel Acc. $\uparrow$}
& mIoU $\uparrow$ & \mbox{Pixel Acc. $\uparrow$} \\

\midrule

\multicolumn{9}{l}{\textit{Semantic Segmentation}} \\

SAM3
& 0.4220 & 0.5588
& 0.3553 & 0.5250
& \textbf{0.4541} & 0.5211
& 0.4067 & 0.5326 \\

SAM3 (Finetuned)
& 0.4043 & 0.7091
& 0.3574 & 0.7181
& 0.4213 & 0.6927
& 0.3916 & 0.7070 \\

SAM3 + PanoViT
& \textbf{0.4646} & \textbf{0.7710}
& \textbf{0.3789} & \textbf{0.7649}
& 0.4501 & \textbf{0.7534}
& \textbf{0.4259} & \textbf{0.7625} \\

\bottomrule
\end{tabularx}
\end{table*}

\begin{table*}[t]
\centering
\caption{Performance comparison with nearly identical patch counts
on Stanford2D3D and Structured3D.}
\label{tab:matched_patches}
\small
\setlength{\tabcolsep}{4pt}

\newlength{\methodwidth}
\newlength{\patchwidth}
\setlength{\methodwidth}{3.0cm}
\setlength{\patchwidth}{1.5cm}

\begin{tabularx}{\linewidth}{
    @{}
    p{\methodwidth}
    >{\centering\arraybackslash}p{\patchwidth}
    *{8}{>{\centering\arraybackslash}X}
    @{}
}
\toprule
& & \multicolumn{4}{c}{Stanford2D3D}
    & \multicolumn{4}{c}{Structured3D} \\
\cmidrule(lr){3-6}
\cmidrule(lr){7-10}

Method & \# Patches
& AbsRel $\downarrow$ & RMSE $\downarrow$
& $\delta_1 \uparrow$ & $\delta_2 \uparrow$
& AbsRel $\downarrow$ & RMSE $\downarrow$
& $\delta_1 \uparrow$ & $\delta_2 \uparrow$ \\
\midrule

DA3
& 2592 & 0.2352 & 0.5549 & 0.6631 & 0.9003
& 0.2801 & 0.4111 & 0.5763 & 0.8652 \\

DA3 (Finetuned)
& 2592 & 0.1306 & 0.4004 & 0.8374 & 0.9482
& 0.1242 & 0.2592 & 0.9177 & 0.9668 \\

DA3 + PanoViT
& 2589 & \textbf{0.0934} & \textbf{0.3532}
& \textbf{0.9140} & \textbf{0.9760}
& \textbf{0.1133} & \textbf{0.2399}
& \textbf{0.9235} & \textbf{0.9683} \\

\bottomrule
\end{tabularx}

\vspace{8pt}

\begin{tabularx}{\linewidth}{
    @{}
    p{\methodwidth}
    >{\centering\arraybackslash}p{\patchwidth}
    *{6}{>{\centering\arraybackslash}X}
    @{}
}
\toprule

Method & \# Patches
& mIoU $\uparrow$ & mAcc $\uparrow$ & PixAcc $\uparrow$
& mIoU $\uparrow$ & mAcc $\uparrow$ & PixAcc $\uparrow$ \\
\midrule

SAM3
& 2592 & 0.4067 & \textbf{0.5529} & 0.5325
& 0.1706 & \textbf{0.4262} & 0.7142 \\

SAM3 (Finetuned)
& 2592 & 0.3916 & 0.4733 & \textbf{0.7070}
& 0.1756 & 0.3474 & 0.7438 \\

SAM3 + PanoViT
& 2589 & \textbf{0.4184} & 0.5147 & 0.6890
& \textbf{0.1887} & 0.4158 & \textbf{0.7553} \\

\bottomrule
\end{tabularx}

\end{table*}

\section{Resolution-wise Overlap and Gap Ratio}
\label{supp:resolution_analysis}

\begin{figure}
    \centering
    \includegraphics[width=\linewidth]{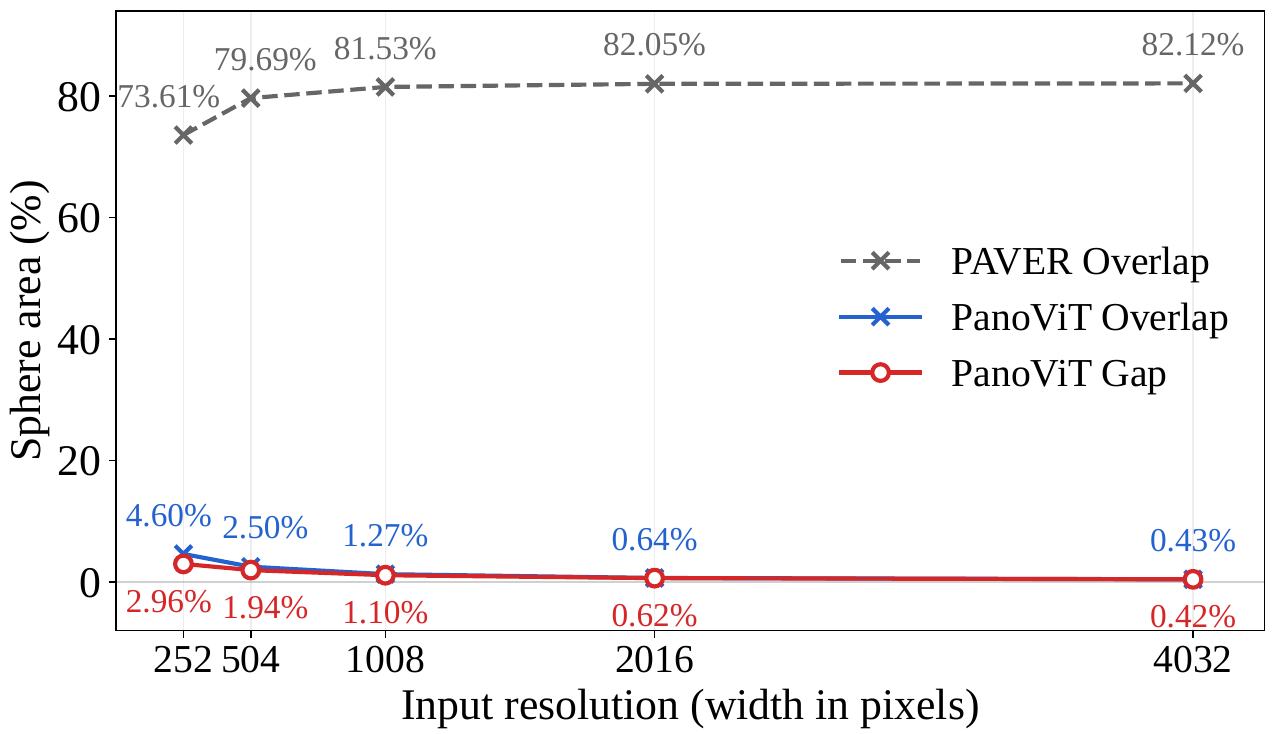}
    \caption{Overlap and gap area percentages of PAVER and PanoViT measured at different resolutions.}
    \label{fig:resolution_sweep}
\end{figure}


The overlap and gap ratios of patches vary with image resolution and patch size. Figure~\ref{fig:resolution_sweep} compares the overlap and gap ratios of PAVER and PanoViT, across five different resolutions. PAVER's overlap ratio increases with resolution, gradually stabilizing at around 82\%. In contrast, both overlap and gap ratios of PanoViT decrease as resolution increases, reaching 0.43\% and 0.42\%, respectively, at a resolution of $2016 \times 4032$. These results indicate that PanoViT becomes more efficient at higher resolutions, which is particularly beneficial given the typically high resolution of panoramic images.

\section{Selection of Zero-Shot Depth Estimation Baselines}


PanoViT aims to enable vision foundation models to effectively operate in the 360° domain. To follow the zero-shot evaluation of vision foundation models, we train on Matterport3D and evaluate on Stanford2D3D and Structured3D, rather than conducting in-domain training and evaluation. To compare PanoViT with existing zero-shot panoramic depth estimation methods, we select PanDA~\cite{cao2025panda}, Depth Any Camera~\cite{guo2025anycam}, UniK3D~\cite{piccinelli2025unik3d}, and DA$^2$~\cite{li20252da_dir}, following the zero-shot comparisons in DA$^2$~\cite{li20252da_dir}. Although these models use different training datasets, all have been evaluated on Stanford2D3D.

Furthermore, Structured3D results were obtained using the publicly available code and checkpoints of each model. PanDA, UniK3D, and DA$^2$ use Structured3D for training, yet PanoViT achieves the second-best performance even against these models. 

Overall, PanoViT achieves competitive performance with zero-shot methods despite using limited training data. Its strong performance against models trained on Structured3D further demonstrates the effectiveness of adapting vision foundation models to the panoramic domain.

\end{document}